\documentclass{article}

\usepackage[dblblindworkshop,final]{neurips_2026}
\workshoptitle{Foundation Models for Temporal Systems: From Forecasting to World Modeling}

\usepackage[utf8]{inputenc}
\usepackage[T1]{fontenc}
\usepackage[hidelinks]{hyperref}
\usepackage{url}
\usepackage{booktabs}
\usepackage{tabularx}
\usepackage{amsmath}
\usepackage{amsfonts}
\usepackage{microtype}
\usepackage{xcolor}
\usepackage{colortbl}
\usepackage{graphicx}

\definecolor{probtrajblue}{HTML}{0072B2}
\definecolor{probtrajorange}{HTML}{D55E00}
\definecolor{referencegray}{HTML}{6B7280}
\definecolor{probtrajtableheader}{HTML}{D1E5F0}
\definecolor{probtrajtablerow}{HTML}{E8F2F8}

\title{\texorpdfstring{\raisebox{-0.2em}{\includegraphics[height=1.25em]{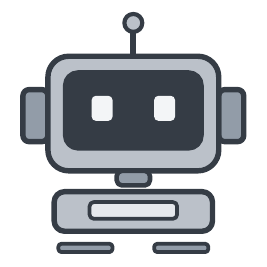}}\hspace{0.3em}}{}ProbTraj: Benchmarking and Post-Training for Probabilistic Forecasting}

\author{%
  \textbf{Yichen Guo\textsuperscript{1,3} \quad Haowen Wang\textsuperscript{3} \quad Yixuan Zhang\textsuperscript{1,3}} \\
  \textbf{Hengshen Chen\textsuperscript{2,3} \quad Lin William Cong\textsuperscript{1} \quad Vincent\textsuperscript{3} \quad Bob\textsuperscript{3}} \\
  \normalfont\textsuperscript{1}Nanyang Technological University \\
  \textsuperscript{2}University of Toronto \quad \textsuperscript{3}Vela Team \\
  \texttt{yichen013@e.ntu.edu.sg}
}
\hypersetup{
  pdftitle={ProbTraj: Benchmarking and Post-Training for Probabilistic Forecasting},
  pdfauthor={Yichen Guo, Haowen Wang, Yixuan Zhang, Hengshen Chen, Lin William Cong, Vincent, Bob}
}

\begin{document}

\maketitle

\begin{abstract}
We present ProbTraj for benchmarking and post-training probabilistic
forecasters. ProbTraj-Bench pairs precisely defined events with forecast
cutoffs, frozen evidence, and resolved outcomes, evaluating probability
quality alongside valid-output coverage. A complementary trajectory-based
method distills tool use and evidence analysis from a separate teacher
corpus, then optimizes forecasts with an outcome-dominated reward. On the
benchmark's 586-case market-blind development set, the final ProbTraj-SFT
and ProbTraj-RL models achieve accuracies of 68.38\% and 72.12\%, with
Brier scores of 0.2037 and 0.1453, respectively. The SFT-to-RL
comparison shows a 3.74-percentage-point accuracy gain and a 28.67\%
relative reduction in Brier score. Together, our benchmark and
post-training method provide a unified framework for developing and evaluating
AI probabilistic forecasting systems.
\end{abstract}

\section{Introduction}

Large language models (LLMs) forecast real-world events from contextual evidence
\citep{zou2022forecasting,halawi2024approaching}; benchmarks cover forecast
questions and prediction markets \citep{karger2025forecastbench,cheng2026polybench}.
Tool-using agents interleave reasoning and actions \citep{yao2023react}, with
reinforcement learning (RL) improving tool use through reward design
\citep{qian2025toolrl} and multi-turn optimization \citep{dong2026agentic}.
Yet trajectory imitation does not directly optimize probabilities against binary
outcomes \citep{turtel2025outcomebased}, and evaluation requires forecast-time
evidence cutoffs \citep{karger2025forecastbench}.
We introduce \textbf{ProbTraj}, combining \textbf{ProbTraj-Bench}, which fixes
events, cutoffs, evidence, and outcomes, with a complementary post-training method.
Weighted supervised fine-tuning (SFT) distills tool use and evidence analysis
from a separate teacher corpus; outcome-guided RL learns fresh trajectories
with frozen evidence and a Brier-dominated reward augmented by tool/evidence
and reasoning scores.

Our contributions are as follows:
\begin{itemize}
  \item We construct \textbf{ProbTraj-Bench}, a temporally grounded
  benchmark with frozen inputs for evaluating probability quality,
  calibration, and valid-output coverage.
  \item We propose a \textbf{two-stage post-training strategy}
  combining dual-view trajectory distillation with outcome-guided
  reinforcement learning for probabilistic forecasting.
  \item On the 586-case market-blind development cohort, our
  \textbf{35B model} achieves lower Brier score and higher accuracy
  than all evaluated closed-source baselines.
\end{itemize}

\section{Method}
\label{sec:method}

\subsection{ProbTraj-Bench: Construction and Evaluation}
\label{sec:task-benchmark}

\begin{figure}[t]
  \centering
  \includegraphics[width=\linewidth]{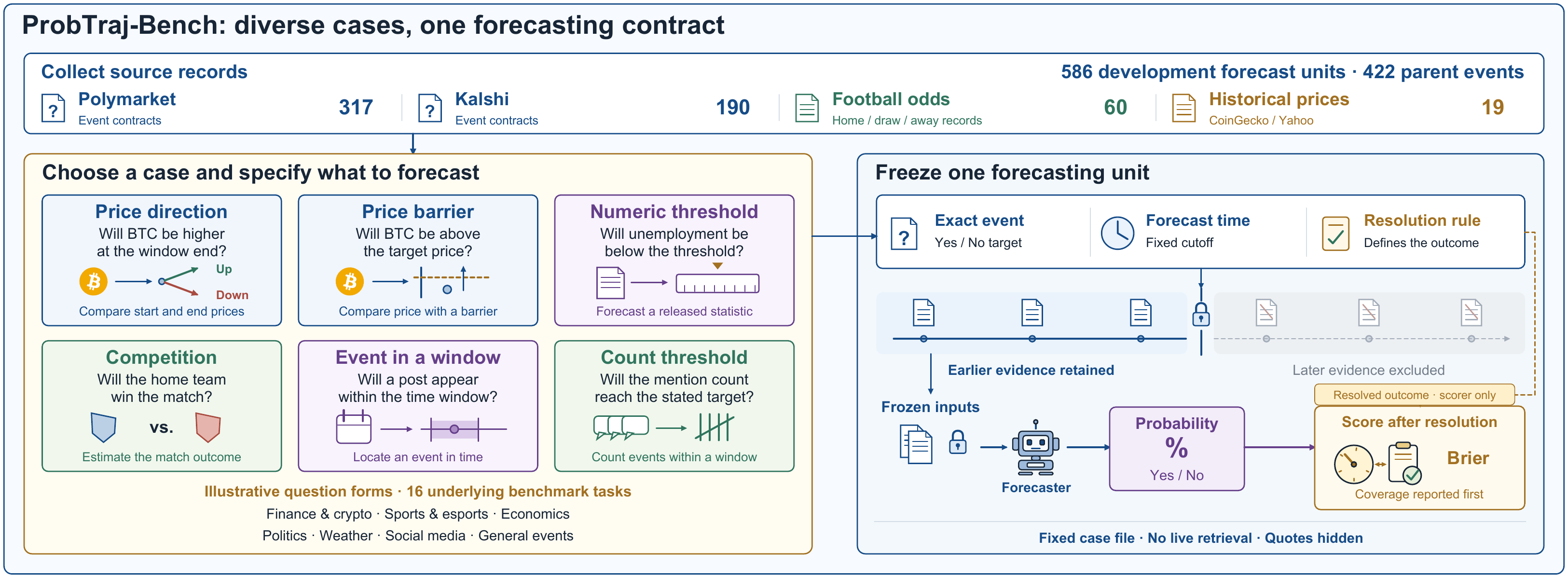}
  \caption{ProbTraj-Bench: data sources, illustrative question forms, and a
  shared evaluation protocol with frozen inputs and outcome-based scoring.}
  \label{fig:benchmark-construction}
\end{figure}

ProbTraj-Bench converts Polymarket and Kalshi records
\citep{polymarketDocs,kalshiMarketData}, football odds, and historical
crypto/stock prices into binary forecast units
(Figure~\ref{fig:benchmark-construction}). Each unit specifies a question $q_i$,
a cutoff $T_i$ before resolution, a rule $r_i$, and frozen evidence
$E_i^{\leq T_i}$ timestamped at or before $T_i$. The rule defines the
authoritative outcome or value, resolution time/window, and label comparison.
After resolution, $y_i=1$ exactly when the observed outcome satisfies $r_i$,
and $0$ otherwise. Platform cases use final settlement; football cases label
home wins positive and draws/away wins negative; price cases apply the stated
direction or threshold to archived prices over the specified window.
Forecasters estimate $p_\theta(y_i=1\mid q_i,T_i,r_i,E_i^{\leq T_i})$.
Related targets share a parent event for deduplication and grouped splitting;
the current version contains 586 units from 422 parent events across seven domains.

Every model receives identical recorded cutoffs, rules, and frozen inputs,
with live retrieval disabled and crypto indicators derived only from
archived prices at $t\leq T_i$. Market quotes are excluded from inputs;
outcomes are available only to the scorer
(Figure~\ref{fig:system-overview}(a)).

\subsection{Dual-View Trajectory Distillation}
\label{sec:trajectory-selection}

Each admitted teacher trajectory is rendered into two views: a native
tool-interaction prefix completed with a canonical structured forecast, and
an analyst input containing folded evidence with the same forecast target
(Figure~\ref{fig:system-overview}(c)). The tool-interaction view supervises
evidence acquisition, while the analyst view supervises evidence-to-probability
mapping, jointly initializing the student for outcome-guided RL.

Admission checks cutoff, provenance, completeness, schema, target probability,
and tool consistency without filtering on settled outcomes. We deduplicate
effective inputs, exclude reserved benchmark identities, and split by parent
event. Rendering and length checks determine retained sequences. The teacher
corpus preserves recorded evidence, including market quotes where present
(Figure~\ref{fig:system-overview}(b)).

To emphasize forecast-bearing fields and tool decisions, Qwen3.5-35B-A3B
minimizes a weighted token loss on rendered sequences $z_{1:L}$:
\begin{equation}
\mathcal{L}_{\mathrm{SFT}}(\theta)=
-\mathbb{E}_{z\sim\mathcal{D}_{\mathrm{SFT}}}
\left[\frac{\sum_{t=2}^{L}w_t\log\pi_\theta(z_t\mid z_{<t})}
{\sum_{t=2}^{L}w_t}\right].
\label{eq:sft}
\end{equation}
Weights $w_t$ are 6 for probability values, 4 for direction values and
assistant tool-call bodies, 1 for other supervised targets, and 0 for inputs,
observations, and padding.

\subsection{Outcome-Guided Trajectory Optimization}
\label{sec:outcome-optimization}

\begin{figure*}[t]
  \centering
  \input{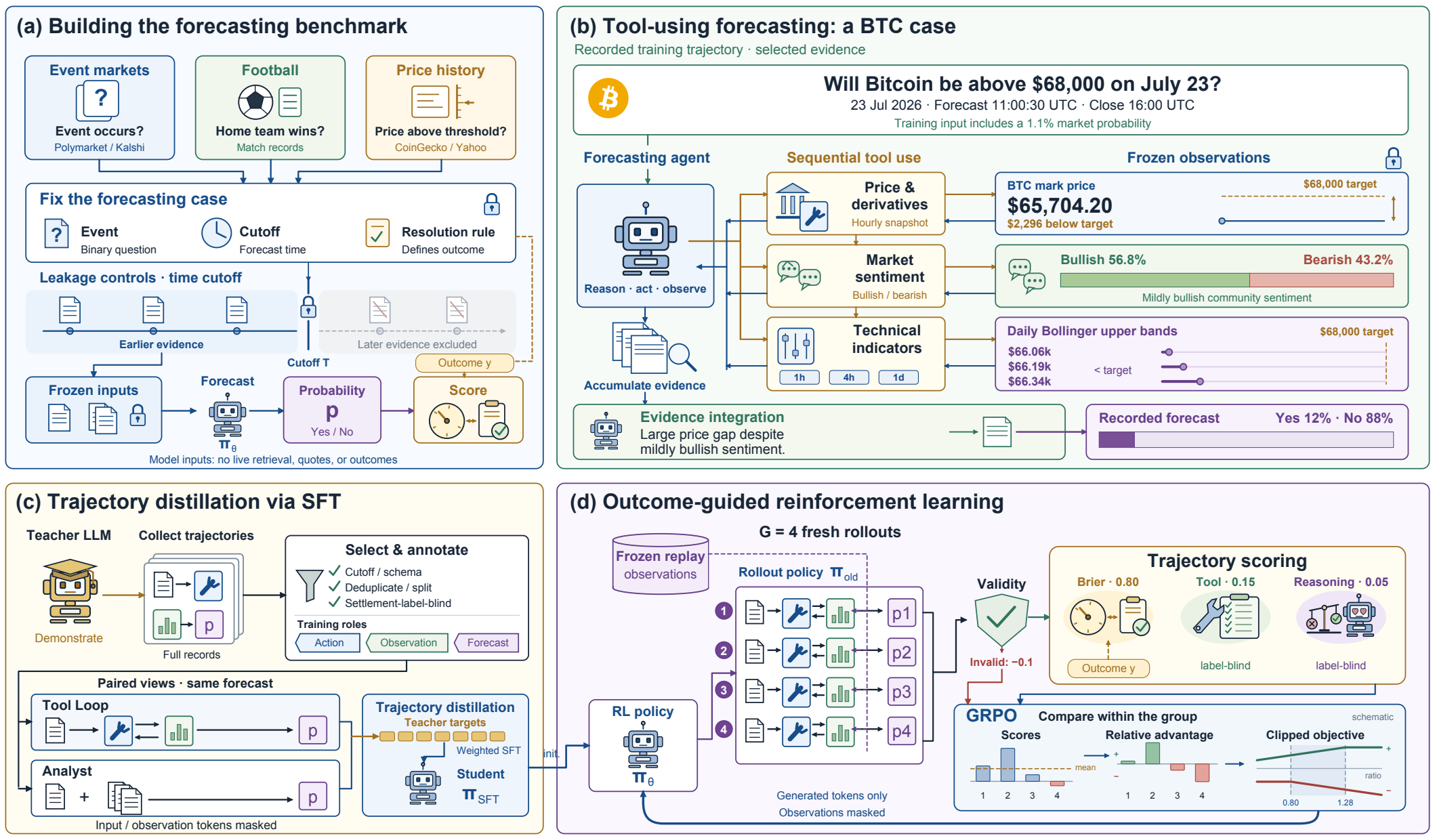}
  \caption{ProbTraj overview: (a) benchmark protocol; (b) a recorded BTC
  training trajectory; (c) trajectory selection and SFT distillation;
  (d) outcome-guided reinforcement learning.}
  \label{fig:system-overview}
\end{figure*}

Following tool-interactive RL \citep{feng2025retool}, the SFT-initialized policy
$\pi_{\mathrm{old}}$ generates $G=4$ fresh trajectories per separate replay case,
selecting predefined tool--argument pairs from history and receiving deterministic
frozen observations. It learns interactions and terminal forecasts in a fixed
evidence environment.

\paragraph{Outcome-dominated reward.}
Each trajectory predicts probability $p_i$ and receives reward
(Figure~\ref{fig:system-overview}(d)):
\begin{equation}
R_i=
\begin{cases}
-0.1, & g_i=0,\\
0.80\bigl[1-(p_i-y)^2\bigr]+0.15s_i^{\mathrm{tool}}
+0.05s_i^{\mathrm{reason}}, & g_i=1.
\end{cases}
\label{eq:reward}
\end{equation}
The gate $g_i$ checks output/action validity. Tool reward averages five binary
criteria---subject relevance, temporal relevance, granularity, validity, and
informativeness---over successful replay records, and is zero after failed
required-call, call-budget, or termination checks. Reasoning reward sums fidelity,
quantitative interpretation, and probability-consistency ratings
(each 0, 1, or 2), divided by six. Both scores lie in $[0,1]$ and are zero
for valid trajectories without successful evidence. Only the Brier term uses
settlement $y$ \citep{brier1950verification,turtel2025outcomebased};
auxiliary assessments are label-blind.

\paragraph{Group-relative trajectory update.}
GRPO \citep{shao2024deepseekmath} uses group-centered advantages
$A_i=R_i-G^{-1}\sum_{k=1}^{G}R_k$ without standard-deviation normalization
\citep{turtel2025outcomebased}, comparing same-case trajectories while retaining
reward scale. We maximize
\begin{equation}
\begin{aligned}
\mathcal{J}(\theta)&=\mathbb{E}_{\mathrm{ret}}\!\left[
\frac{1}{G}\sum_{i=1}^{G}\frac{1}{|\mathcal{I}_i|}
\sum_{t\in\mathcal{I}_i}\ell_{it}(\theta)\right],\\
\ell_{it}(\theta)&=\min\!\left(\rho_{it}A_i,\;
\operatorname{clip}(\rho_{it},0.80,1.28)A_i\right).
\end{aligned}
\label{eq:rl}
\end{equation}
Here $\mathbb{E}_{\mathrm{ret}}$ averages retained rollout groups;
$\mathcal{I}_i$ indexes generated assistant tokens; and
$\rho_{it}=\pi_\theta(z_{it}\mid h_{it})/\pi_{\mathrm{old}}(z_{it}\mid h_{it})$
for token $z_{it}$ after history $h_{it}$. The terminal advantage credits actions
and forecasts; observation tokens are masked. KL-loss and entropy coefficients are zero.
We exclude groups with unavailable scoring or reward standard deviation
$\leq10^{-6}$; otherwise invalid outputs retain their penalty.

\section{Experiments}
\label{sec:experiments}

\paragraph{Training setup.}
Both ProbTraj variants use Qwen3.5-35B-A3B. Dual-view distillation produces
ProbTraj-SFT, whose checkpoint initializes ProbTraj-RL. RL samples four
trajectories per replay case using the reward in Eq.~\ref{eq:reward}.

\subsection{Evaluation Metrics}

For cases $V$ with extracted target probabilities and known outcomes, we report Brier
$|V|^{-1}\sum_{i\in V}(p_i-y_i)^2$, event-probability ECE
\citep{guo2017calibration} (mean forecast versus outcome frequency across ten
equal-width bins), and accuracy.
Coverage $|V|/586$ retains all cases; missing probabilities and
execution errors are separate, without imputation. Latency includes tool calls
and generation rounds; we report median/P95 seconds over all cases, including failures.

\begin{table}[htbp]
  \definecolor{tableqwen}{HTML}{082DFF}
  \definecolor{tableclaude}{HTML}{D97757}
  \definecolor{tablegemini}{HTML}{3186FF}
  \definecolor{tableopenai}{HTML}{000000}
  \newcommand{\modelmark}[1]{\makebox[1.2em][c]{\raisebox{-0.15em}{#1}}\hspace{0.3em}}
  \caption{Comparison of 14 model/stage results on 586 market-blind development cases.
  Bold/underlined scores denote best/second-best.}
  \label{tab:main-results}
  \centering
  \setlength{\tabcolsep}{3pt}
  \begin{tabularx}{\linewidth}{>{\raggedright\arraybackslash}Xrrrrrrr}
    \toprule
    \rowcolor{probtrajtableheader}
    \textbf{Model / stage} & \multicolumn{3}{c}{\textbf{Forecast quality}}
    & \multicolumn{3}{c}{\textbf{Coverage}} & \textbf{Latency (s)} \\
    \rowcolor{probtrajtableheader}
    & \textbf{Brier $\downarrow$} & \textbf{Acc. $\uparrow$} & \textbf{ECE $\downarrow$}
    & \textbf{Valid \%} & \textbf{Missing} & \textbf{Error} & \textbf{Med./P95} \\
    \midrule
    \rowcolor{tableqwen!6}
    \modelmark{\includegraphics[height=0.9em]{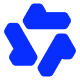}}Qwen3.5-35B-A3B & 0.2511 & 0.6485 & 0.1505 & 100.00 & 0 & 0 & 12.4 / 30.4 \\
    \rowcolor{tableqwen!6}
    \modelmark{\includegraphics[height=0.9em]{figures/assets/model_brands/qwen.png}}Qwen3.5-122B-A10B & 0.2310 & 0.6141 & 0.1373 & 99.49 & 3 & 0 & 10.4 / 32.7 \\
    \rowcolor{tableqwen!6}
    \modelmark{\includegraphics[height=0.9em]{figures/assets/model_brands/qwen.png}}Qwen3.5-397B-A17B & 0.2454 & 0.6308 & 0.1386 & 99.83 & 0 & 1 & 14.0 / 29.9 \\
    \midrule
    \rowcolor{tableclaude!6}
    \modelmark{\includegraphics[height=0.9em]{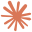}}Sonnet 4.6 & 0.2146 & 0.6712 & 0.0860 & 99.66 & 2 & 0 & 29.0 / 46.0 \\
    \rowcolor{tableclaude!6}
    \modelmark{\includegraphics[height=0.9em]{figures/assets/model_brands/claude.png}}Opus 4.8 & 0.2075 & \underline{0.6961} & 0.1117 & 97.44 & 15 & 0 & 23.3 / 35.9 \\
    \rowcolor{tableclaude!6}
    \modelmark{\includegraphics[height=0.9em]{figures/assets/model_brands/claude.png}}Sonnet 5 & 0.2052 & 0.6912 & \underline{0.0828} & 95.05 & 29 & 0 & 34.2 / 60.7 \\
    \midrule
    \rowcolor{tablegemini!6}
    \modelmark{\includegraphics[height=0.9em]{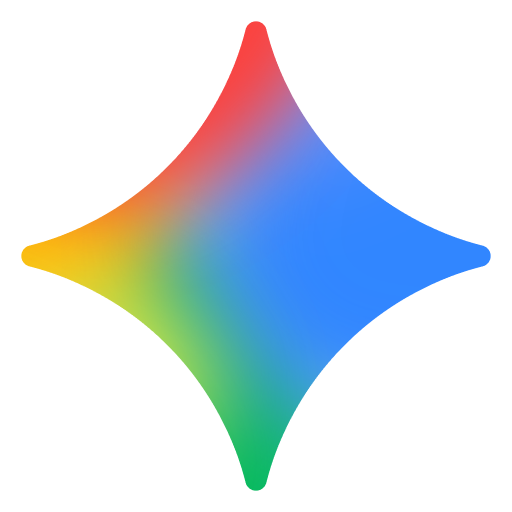}}Gemini 3 Flash & 0.2266 & 0.6555 & 0.1162 & 97.10 & 17 & 0 & 38.2 / 58.4 \\
    \rowcolor{tablegemini!6}
    \modelmark{\includegraphics[height=0.9em]{figures/assets/model_brands/gemini.png}}Gemini 3.1 Pro & 0.2118 & 0.6788 & 0.0859 & 98.29 & 10 & 0 & 38.1 / 80.9 \\
    \rowcolor{tablegemini!6}
    \modelmark{\includegraphics[height=0.9em]{figures/assets/model_brands/gemini.png}}Gemini 3.5 Flash & 0.2265 & 0.6789 & 0.1261 & 97.27 & 16 & 0 & 23.0 / 50.1 \\
    \midrule
    \rowcolor{tableopenai!5}
    \modelmark{\includegraphics[height=1.1em]{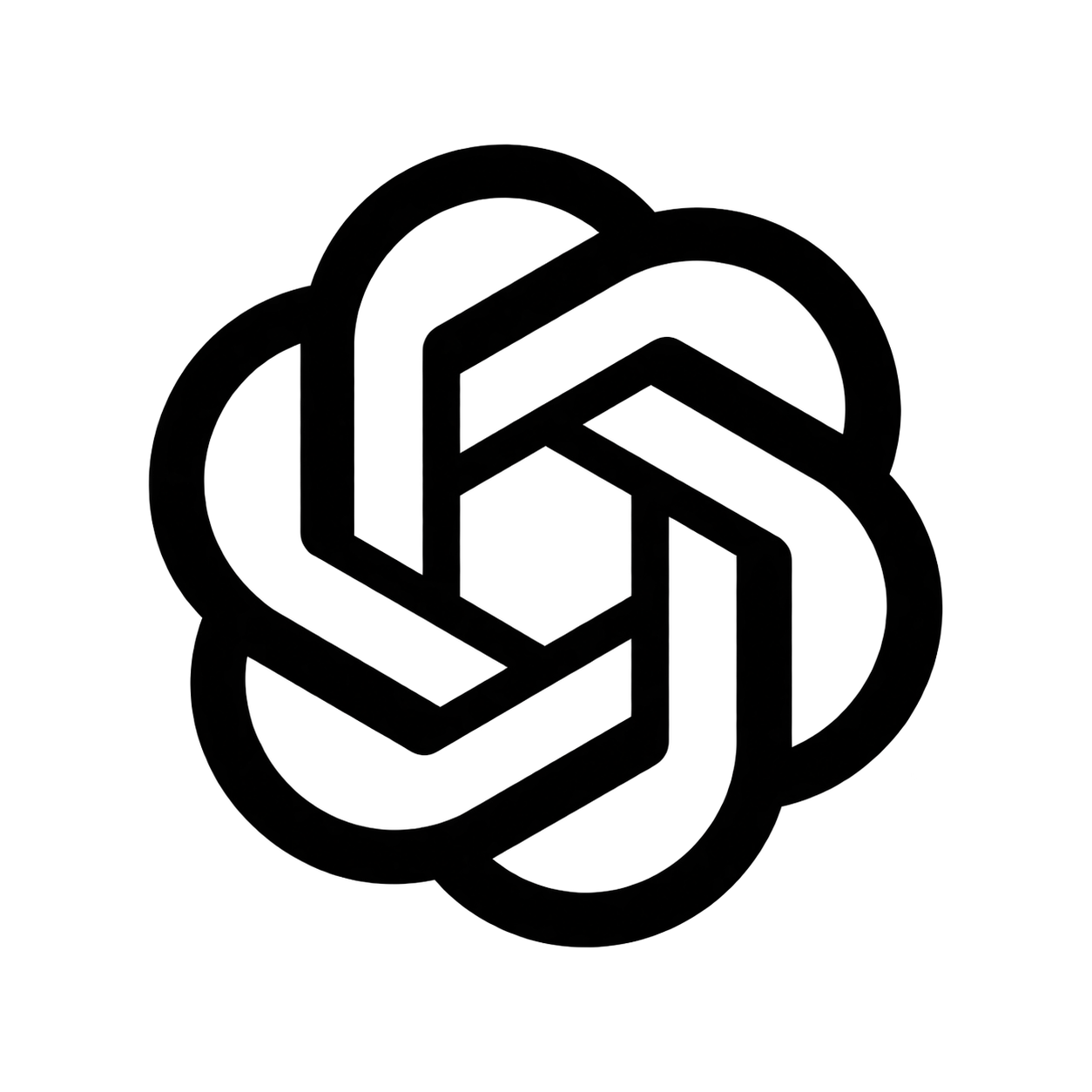}}GPT-5.4 & 0.2053 & 0.6918 & 0.0831 & 99.66 & 2 & 0 & 22.7 / 37.1 \\
    \rowcolor{tableopenai!5}
    \modelmark{\includegraphics[height=1.1em]{figures/assets/model_brands/openai.png}}GPT-5.5 & 0.2108 & 0.6638 & \textbf{0.0813} & 100.00 & 0 & 0 & 31.3 / 59.2 \\
    \rowcolor{tableopenai!5}
    \modelmark{\includegraphics[height=1.1em]{figures/assets/model_brands/openai.png}}GPT-5.6 Terra & 0.2346 & 0.5959 & 0.1378 & 99.66 & 2 & 0 & 16.9 / 36.4 \\
    \midrule
    \rowcolor{probtrajtablerow}
    \modelmark{\includegraphics[height=0.9em]{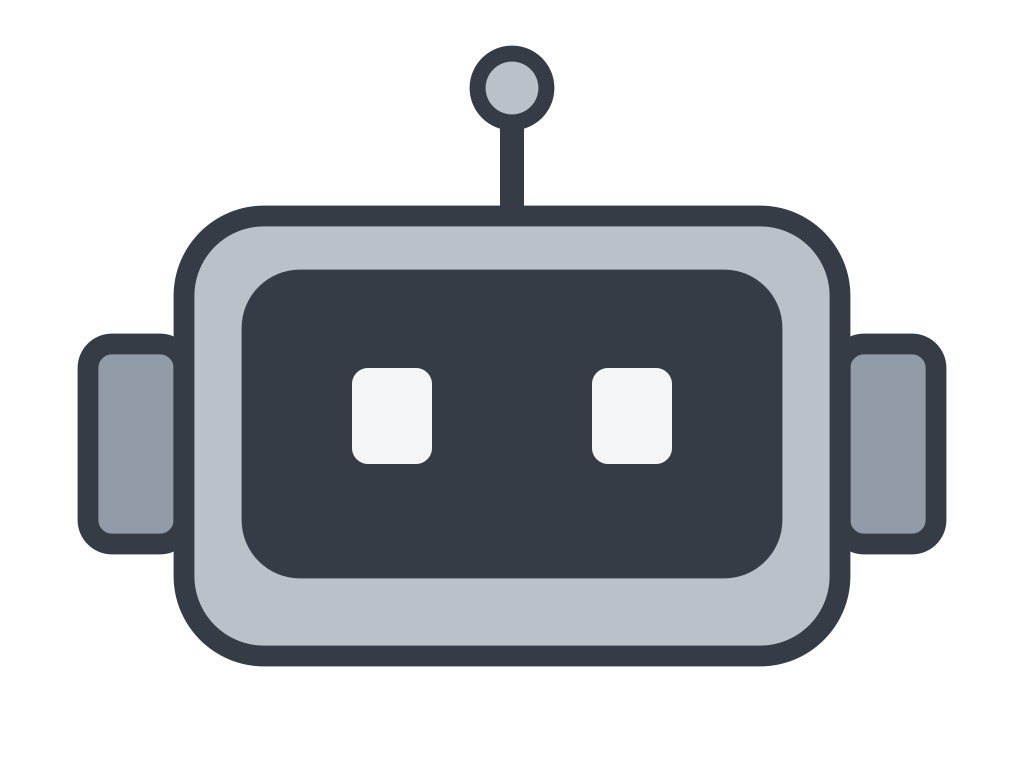}}ProbTraj-SFT & \underline{0.2037} & 0.6838 & 0.1211 & 98.98 & 6 & 0 & 10.4 / 31.2 \\
    \rowcolor{probtrajtablerow}
    \modelmark{\includegraphics[height=0.9em]{figures/assets/model_brands/probtraj.png}}\textbf{ProbTraj-RL} & \textbf{0.1453} & \textbf{0.7212} & 0.1456 & 100.00 & 0 & 0 & 6.6 / 22.4 \\
    \bottomrule
  \end{tabularx}
\end{table}

\subsection{Model Comparison}

The 35B-parameter ProbTraj-RL attains the lowest Brier (0.1453) and highest
accuracy (72.12\%) among all 12 evaluated open- and closed-source baselines,
including the 122B and 397B Qwen models
(Table~\ref{tab:main-results}). Relative to ProbTraj-SFT (Brier 0.2037;
accuracy 68.38\%), Brier falls by 28.67\% and accuracy rises by 3.74
percentage points. Valid-output coverage increases from 98.98\% to 100\%.
These development-set gains support trajectory distillation followed by
outcome-guided optimization for probabilistic forecasting.

Comparisons use model-specific decoding settings and token budgets.
ProbTraj latency values are approximate.

\section{Conclusion}
\label{sec:conclusion}

ProbTraj unifies a temporally grounded forecasting benchmark with dual-view
trajectory distillation and outcome-guided optimization. On the market-blind
development cohort, ProbTraj-RL improves Brier score, accuracy, and valid-output
coverage over ProbTraj-SFT. Together, the benchmark and post-training method
provide a unified framework for developing and evaluating probabilistic
forecasters.

\clearpage

{\small
\bibliographystyle{plainnat}
\bibliography{references}
}



\end{document}